\documentclass{article}

\usepackage{PRIMEarxiv}

\usepackage[utf8]{inputenc} % allow utf-8 input
\usepackage[T1]{fontenc}    % use 8-bit T1 fonts
\usepackage{hyperref}       % hyperlinks
\usepackage{url}            % simple URL typesetting
\usepackage{booktabs}       % professional-quality tables
\usepackage{amsfonts}       % blackboard math symbols
\usepackage{nicefrac}       % compact symbols for 1/2, etc.
\usepackage{microtype}      % microtypography
\usepackage{lipsum}
\usepackage{fancyhdr}       % header
\usepackage{graphicx}
\usepackage{listings}%
\usepackage{natbib}
\graphicspath{{media/}}     % organize your images and other figures under media/ folder

\title{A Vision Model for Localisation and Motion Prediction in Autonomous Guidewire Navigation
}

\author{
  Phurin Rintanalert \\
  School of Biomedical Engineering \& Imaging Sciences \\
  King's College London \\
  London\\
   \And
  Weiyuan Deng \\
  School of Biomedical Engineering \& Imaging Sciences \\
  King's College London \\
  London\\
    \And
  Harry Robertshaw \\
  School of Biomedical Engineering \& Imaging Sciences \\
  King's College London \\
  London\\
   \And
  Thomas Booth \\
  School of Biomedical Engineering \& Imaging Sciences \\
  King's College London \\
  London\\
    \And 
  Alejandro Granados \\
  School of Biomedical Engineering \& Imaging Sciences \\
  King's College London \\
  London\\
  \texttt{Alejandro.Granados@kcl.ac.uk} \\
}

\begin{document}
\maketitle

\begin{abstract}
\textbf{Purpose:} Autonomous endovascular navigation requires continuous, marker-free localisation of the guidewire and prediction of its next motion. We aim to estimate both from a fluoroscopy image, while establishing what a motion predictor requires from the localiser. \textbf{Methods:} We propose a pipeline which localises the guidewire using nodes placed at fixed distances from the tip, and forecasts their motion three frames ahead from the localised nodes and command. We evaluated the pipeline using two different datasets (constant insertion and policy-based navigation). Localisation was also evaluated on a real fluoroscopy dataset. 
\textbf{Results:} ResNet-18 with graph head was the most accurate localiser, with its advantage extending to motion predictions and outperforming DINOv3 (cosine direction: 0.750 vs. 0.615). Given the policy's command, the predictor also outperformed the kinematic rule using the same command information (cosine direction: 0.922 vs. 0.824). Evenly spread node placement localised the tip as accurately as the tip-anchored node placement, but displacement differed from true motion by 58\%.
\textbf{Conclusion:} Motion prediction was limited by the localiser's accuracy in simulation, so better localisation led to improvement. Future work should test the pipeline on real data with recorded commands. 
To our knowledge, this is the first evaluation of motion forecasting ground on an image-based localiser.

\end{abstract}

% keywords can be removed

%\keywords{Guidewire Localisation, Motion prediction, Fluoroscopy, Vision Encoder}

\section{Introduction}
Endovascular interventions treat various conditions that span coronary, peripheral, neurovascular and aortic pathologies from inside the vessel in a minimally invasive manner~\cite{Rafii2014}. However, their availability can be constrained by the number of trained personnel and equipment~\cite{ssnap2026state}. In an endovascular procedure, the operator must continuously locate a thin and highly deformable guidewire within low-contrast 2D images, often over several hours and even when the guidewire is partially or fully obstructed from view. This imposes sustained cognitive load and ionising radiation on the clinical team. Automation of tracking, as part of a computer-vision-aided process or within a closed-loop autonomous navigation system, may reduce occupational risk, while potentially increasing accessibility for patients to life-saving procedures~\cite{ROBERTSHAW2023}.

Although approaches such as reinforcement learning (RL) have been demonstrated \textit{in silico} and \textit{in vitro} testbeds, there remains a lack of evidence for their clinical translation~\cite{ROBERTSHAW2023}. Deep learning and segmentation architectures for guidewire tracking in fluoroscopy images have shown promising results across experimental modalities and publicly available datasets~\cite{ROBERTSHAW2026}. Developing an accurate guidewire tracking system may enhance the success of autonomous navigation systems using RL~\cite{ROBERTSHAW2024}. Notably, guidewire tracking has already shown to be feasible in non-robotic settings, as a learning-based tracking system was recently integrated into a neurointerventional workflow, achieving notification precision of 94.7\% and recall of 93.2\%~\cite{sandersaitracking}.

Existing work largely performs segmentation of the wire into per-frame masks \cite{ROBERTSHAW2026,HUANG2024}, which show the wire shape but not where each part of the guidewire moves from one frame to another. In this study, we represented the guidewire using nodes, allowing each point to be followed over time. We propose a combined pipeline with a localiser that places the nodes in each frame feeding a motion predictor that forecasts the nodes' displacement over time. This work contributes:
1) a localiser (ResNet-18 with graph head) compared with a foundation model (DINOv3) through an ablation ladder,
2) a motion predictor conditioned on the policy's command and trained on cross-fitted localiser's predictions, and
3) a node placement scheme ablation which examines number of nodes and anchoring on accuracy and subsequent motion prediction.

\section{Methods}\label{sec2}

\subsection{Problem formulation} \label{sec:problem_formulation}

\textbf{Inputs and guidewire representation:} A fluoroscopy sequence is a series of frames $\{x_t \mid t = 1, \dots, T\}$. The guidewire in frame $t$ is represented by $n$ nodes along its length, indexed $k = 1, \dots,n$. The node $k$ lies at a distance $d_{t,k}$ from the tip. Each node holds a position $P_t = p_{t,1}, \dots,p_{t,n}$ and a visibility mask $m_{t,k} \in \{0,1\}^n$ where $m_t = 1$ if $d_{k}$ is available. Three node placement schemes were used: a) 33 tip-anchored, b) 10 tip-anchored, and c) 10 evenly spread.
For tip-anchored placement, distance $d_{t,k} = d_{k}$ therefore each node $k$ follows the same piece of wire throughout the episode. For evenly spread placement, the distance scales as guidewire length $\ell_t$ grows $d_{t,k} = \frac{k-1}{n-1} L_t$.

\noindent \textbf{Localisation:} A localisation model $f_{\theta}$ predicts the node positions $\hat{P}_t$ and visibility $\hat{m}_t$ for each frame $x_t$, where $\theta$ are the weights learned during training:
\begin{equation}
 \{\hat{P}_t , \hat{m}_t\} = f_\theta({x_t})
\label{eq:floc}
\end{equation}

\noindent \textbf{Motion prediction:} The ground truth motion target for $k$ has its displacement vector $v_{t,k}$ averaged over the next three frames $v_{t,k} = (q_{t+3,k}-q_{t,k})/3$ where $q_{t,k}$ are nodes placed along the 3D wire and projected on the image (Section~\ref{sec:motion_prediction}). The motion prediction model $g_\phi$ outputs $\hat{v}_{t,k}$ which is its prediction of $v_{t,k}$ for each node $k$ (Eq. \ref{eq:vtk}). $g_\phi$ reads the last 8 frames of the localisation model's outputs and optionally, the policy's commands $c_{t}$, which consist of insertion and rotation speeds. $c_{t+1}$ is the command the policy has chosen after observing $t$. 
\begin{equation}
\hat{v}_{t,k} = g_\phi(\hat{P}_{t-L+1:t}, \hat{m}_{t-L+1:t},c_{t-L+1:t}, c_{t+1})
\label{eq:vtk}
\end{equation}

\begin{figure}[]
\centering
\caption{The coupled localisation and motion prediction pipeline.}
\includegraphics[scale = 0.60]{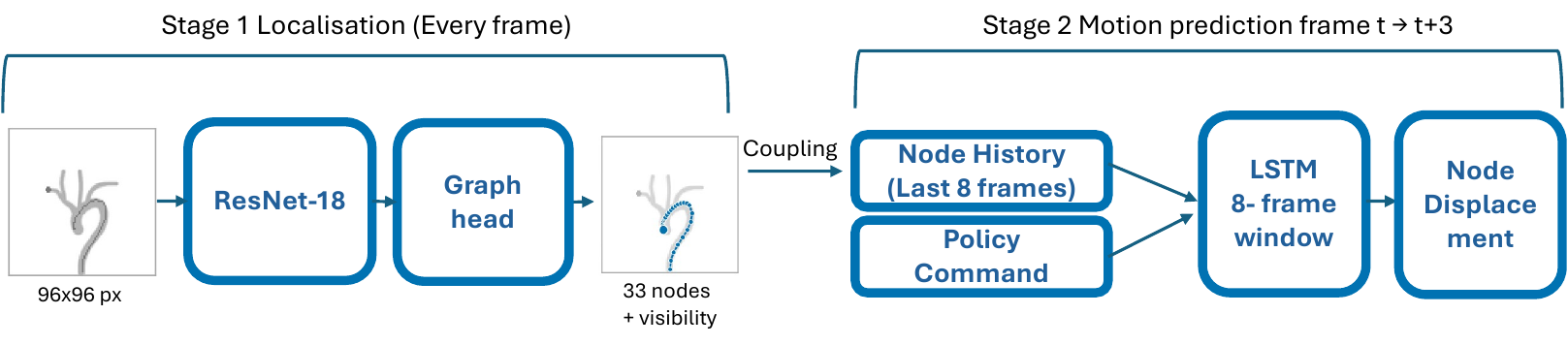}
\end{figure}

\subsection{Dataset}

Data were collected in the open-source endovascular simulator stEVE~\cite{KARSTENSEN2025110844}. Fluoroscopy-like images were generated by projecting 3D aortic arch models and guidewire onto a $96 \times 96$ 2D image. Each episode used a new generated anatomy, sampled from the Type-I aortic arch template~\cite{Wu2026}, and scaled independently in width and height by 0.7-1.3 to ensure diversity. Two datasets of 70 episodes each differed only in the guidewire movement. In Fixed Action (\textit{F}), the guidewire moved with a constant translation of 35\,mm/s and 1.0\,rad/s of rotation per frame. Navigation (\textit{N}) used a scripted policy that advances, retracts, steers, pauses and rotates. For detailed description of each dataset, see Supplementary S1.
Each frame stores an image, the 2D and 3D guidewire polylines and the action applied. Each dataset was split by episode into 32 training, 8 validation and 30 test episodes to ensure no episode has frames in more than one split.

\subsection{Guidewire representation}
Our proposed guidewire representation used 33 tip anchored nodes. Nodes were placed at 3\,mm intervals in the tip section (0--30\,mm), 7\,mm intervals in the middle section (30--100\,mm), and at 20\,mm intervals in the proximal section (100--340\,mm). The denser placement near the tip aimed to capture the faster movement and increased angulations of the tip when compared to the proximal base. Additionally, it gave a fixed identity to each node, so a given node always referred to the same distance from the tip regardless of insertion depth. Localisation nodes were placed along the 2D wire. 

As the wire tilts into and out of the image plane, the node position at $d_{t,k}$ on the projected wire may correspond to a different distance on the actual 3D wire, resulting in unexpected displacement along the wire. Motion nodes, therefore, are placed at the same distance $d_{t,k}$ in the 3D wire before being projected into the image so that each node follows the same piece of wire. For ablation test, we used a total of 10 tip-anchored nodes (at 0, 12, 21, 37, 58, 86, 120, 200, 260 and 340\,mm) to isolate the effects of dense vs. sparse node placement on accuracy. An additional comparison used 10 evenly spread nodes along the guidewire length to isolate the effect of tip-anchoring. 

Tip-anchored node placement stopped at the last distance that fitted, whereas the evenly spread scheme placed the last node at the end of the wire observed proximally. A curve error computed over the whole wire could unfairly penalise tip-anchored node placement scheme for the section of the wire that they do not cover. Therefore, each pair of the scheme was compared over the section of the wire both cover, from the tip to the end of the shorter coverage. To measure node placement on motion, we measured displacement when the same node is re-applied at $t+3$ against where the wire actually moved, with the difference reported as a share of the wire's motion. 

\begin{figure}[]
\centering
\caption{Node placement schemes on a held-out test frame. (a) 33 nodes at fixed distances behind the tip, (b) 10 nodes anchored the same way, (c) 10 nodes spread evenly along the wire}
\includegraphics[scale = 0.50]{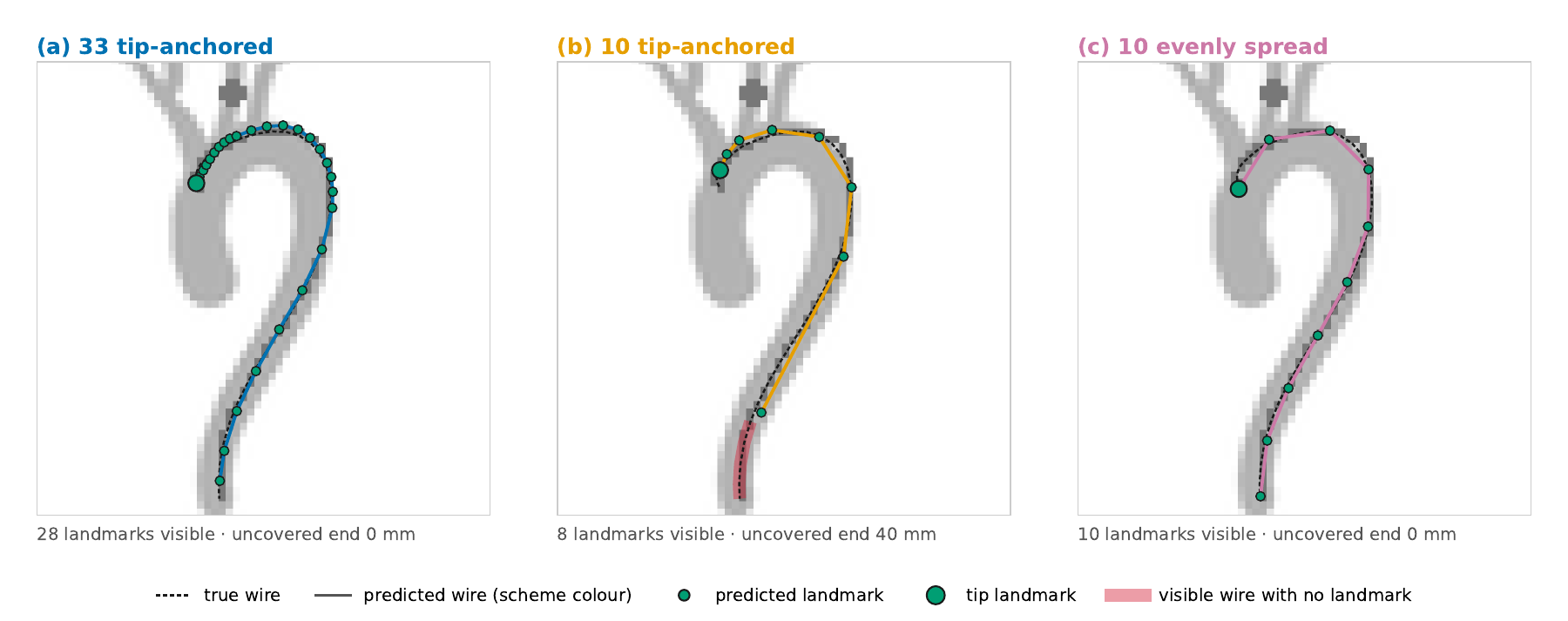}
\end{figure}

\subsection{Localisation}
We compared two different backbones:  
1) ResNet-18~\cite{he2016deep}: initialised from ImageNet weights and fine-tuned end to end. It consisted of a $7 \times 7$ stem convolution followed by four stages of two residual blocks with each block consisting of two $3 \times 3$ convolutions that ends with a skip connection. It is followed by a final fully connected layer giving a total of 18 layers. 
2) DINOv3~\cite{siméoni2025dinov3}: a vision transformer pretrained by self-supervision and frozen (21.5M parameters ViT-S/16). Frames were divided into $16 \times 16$ patches, with each patch projected linearly into a 384 dimensional token which was processed by 12 transformer layers with multi-head self attention. The positional information was given by the rotary position embedding. Only the patch tokens of the output were used by the convolutional adapter and graph head to predict node location. 

We evaluated each of the encoder architectures with a graph convolution network head, replacing the linear regression head, as the 33 nodes were along one continuous guidewire. The model assumed the nodes as a fixed graph with edges between adjacent nodes where node $k$ is connected to $k-1$ and $k+1$ from tip to base with each node having a self-loop. To avoid nodes with more edges having more influence than those with less neighbours, we applied the normalisation method $H^{(l+1)} = \sigma(\hat{A}H^{(l)}W^{(l)})$~\cite{kipf2017semisupervised}. Here, $H^{(l)}$ is the feature matrix at layer $l$, $W^{(l)}$ is the weight matrix at $l$, $\hat{A}$ is the normalised adjacency matrix with self-loops, and $\sigma$ is a ReLU activation function.

The encoder’s feature vector was projected through a single linear layer into a 128-dimensional embedding for each of the 33 nodes. A learned per-node embedding was added and followed by three layers of graph convolution, each with a ReLU activation and residual connection. Finally, two linear layers mapped the 128-dimensional feature to its 2D coordinates and to a visibility logit.

\subsection{Motion prediction}\label{sec:motion_prediction}
All motion prediction models were scored on the displacement averaged over the next three frames (Section~\ref{sec:problem_formulation}). This approach was adopted as during periods where the guidewire moves very little, the signal (movement) to noise (error between the predicted position relative to the true position) ratio decreases.

The motion prediction $g_\phi$ was a long short-term memory network (LSTM), the 33 nodes were flattened per frame and the previous eight frame sequence were passed through an LSTM with 256 hidden units. The last layer was mapped by a two-layer Multilayer Perceptron (MLP) to the displacement of all 33 nodes.

The commands came from a scripted navigation policy which had access to the simulator's internal state. Command history specifically refers to the change in insertion (mm) and rotation (rad) that the guidewire achieved through the eight frame history. The next command was the action about to be sent by the policy after observing the current frame (Section~\ref{sec:problem_formulation}). We compared three different input variations: localised node history alone, localised node history with the command history $c_{t-L+1:t} \mid L = 8$ and localised node history with the command history and the next command $c_{t+1}$.

Since $g_\phi$ receives the localiser's predictions rather than ground truth at deployment, it was trained on cross-fitted localiser's predictions. The 32 episodes of the training dataset were split into four folds of eight episodes. For each fold, a separate localiser was trained on the 24 episodes and predicted held-out eight episodes. This produced a set of predictions from the training episodes that the models had not seen prior, meaning prediction errors were representative of deployment. These localisers were only used to generate training input for $g_\phi$; the localiser remained unchanged.

As node motion generally ran along the wire, we introduced a kinematic rule that assumed the wire slides along its own length where at $t$, every node would move along the tangent of the predicted wire while ignoring rotation. If kinematic rule speed was compared with the command history regimen, then mean insertion over previous three frames was used, while if it was compared with the next command regimen, then translation speed about to be sent was used. 

\subsection{Sim-to-real validation}
Localisation was validated on the Guide3D dataset~\cite{jianu2024guide3d}, providing biplanar phantom fluoroscopy videos with a guidewire annotated as a polyline in each frame. The guidewire used is representative of those commonly used in endovascular interventions.

With only 13 annotated sequences, we used a five fold cross validation approach split by sequence, testing every sequence once. One unannotated sequence was used to calibrate the corruption training later. Two views of the same sequence were always kept in the same fold. The folds were stratified by the dataset’s two conditions (with fluids/ without fluids and angled or straight guidewire) to give 3, 3, 3, 2 for training and 2 for test. One sequence from the training set was held out as a validation set. Every model underwent fine-tuning on the Guide3D dataset.
 Simulation frames were also trained with realistic corruptions which was calibrated on one unannotated, Guide3D sequence held-out of every fold. For details, see Supplementary S2.

 \subsection{Evaluation and statistical analysis}
All models were trained on an Apple M4 (MPS). Training took $\leq$164\,min per run for the localiser and $\leq$1.2\,min per run for the motion predictor. Median inference time was 3.9\,ms per frame. 
Localisation was scored against nodes that existed in the same frame using the ground truth visibility mask. The curve error between ground truth and predictions were scored using average symmetric surface distance (ASSD)~\cite{Heimann2009}. The predicted curve and the ground truth were resampled every 1\,mm. For every point of the predicted curve, we took the distance to the nearest point on the ground truth curve and vice versa. The ASSD is the mean of these two averaged distances.

Motion predictions were evaluated on nodes moving at least 0.97\,mm/frame by end point error (EPE; the euclidean distance between the predicted and ground truth velocity of a node in mm/frame), and direction cosine (DirCos, the cosine of the prediction and ground truth velocity). As these two metrics can achieve high scores with predictors that carried no information about motion, they were also compared with a trivial baseline. For EPE this was a zero vector which scores well whenever the true motion is small, and for DirCos it was a constant vector (the mean velocity of each node in the entire training set). Persistence floor, which holds the localiser last observed step over the next three frames, was included as a reference.

Paired comparisons over each test episode used Wilcoxon signed-rank test, with Holm correction within each family of related comparisons. Significance was considered at Holm's adjusted $p <0.05$. This test was chosen as per-episodes differences were often skewed towards a few difficult episodes, and the number of episodes used were small. As each episode has distinct anatomies, it satisfies independency of paired units.

\section{Results}\label{sec3}
\subsection{Localisation in simulation}
With both backbones frozen and with the same graph head, ResNet-18 had lower tip error (\textit{F}: $p = 0.033$; \textit{N}: $p = 0.012$) and ASSD (\textit{F}: $p = 0.016$; \textit{N}: $p = 0.045$) than DINOv3 (Table~\ref{tab:results1}). End-to-end fine-tuning of the ResNet-18 lead to reduction of tip error by 2.73\,mm on \textit{F} and 4.12\,mm on \textit{N}, and ASSD by 0.48 on \textit{F} and 0.65 on \textit{N} (all $p<0.001$). Against the same fine-tuned ResNet with linear outputs, the graph head improved tip error on both datasets (\textit{F}: $p = 0.0049$, \textit{N}: $p = 0.021$) and the ASSD on \textit{F} ($p = 0.0083$) but not on \textit{N} ($p = 0.63$). When the ResNet-18 + graph head model was trained on variable motions of \textit{N} and tested on \textit{F}, the localisation error decreased compared to when trained on solely \textit{F}  (tip error: 3.80\,mm vs 4.72\,mm, $ p = 1.1 \times 10^{-4}$) while  ASSD difference is not significant (1.39\,mm vs 1.52\,mm, $p= 0.15$). When trained on \textit{F} and tested on \textit{N} dataset, both metrics increased significantly (tip error: 13.25\,mm vs 4.28\,mm, ASSD: 3.72\,mm vs 1.82\,mm; both $p \leq3.1 \times 10^{-7}$).

\begin{table}[]
\footnotesize
\caption{Localisation model performance over three seeds per episode (in mm). \textit{N}: Navigation dataset, \textit{F}: Fixed Action dataset. ASSD: average symmetric surface distance in mm. Results are mean (std), where bold denotes best value in each column.}
\begin{tabular*}{\textwidth}{@{\extracolsep\fill}lcccc}
\toprule
\textbf{Model} & \textbf{Tip error, \textit{N}} & \textbf{ASSD, \textit{N}} & \textbf{Tip error, \textit{F}} & \textbf{ASSD, \textit{F}} \\
\midrule
\textbf{ResNet-18 + graph head}      & \textbf{4.28} (0.27) & \textbf{1.82} (0.12) & \textbf{4.72} (0.12) & \textbf{1.52} (0.08) \\
ResNet-18, linear outputs            & 4.73  (0.36)         & 1.84 (0.11)          & 5.28 (0.15)         & 1.68 (0.09)         \\
ResNet-18 frozen + graph head        & 8.39  (0.62)        & 2.47 (0.06)         & 7.44 (0.35)          & 2.00 (0.13)         \\
DINOv3 frozen + graph head  & 10.15 (0.83)        & 2.66 (0.09)          & 8.70 (0.61)         & 2.23 (0.09)          \\
\bottomrule
\end{tabular*}
\label{tab:results1}
\end{table}

\begin{figure}[]
\caption{Held-out test frames on both datasets. Columns are frames from 10th, 50th, 90th and 98th percentiles of the ResNet-18 + graph head's ASSD over all test frames in each dataset.}
\centering
\includegraphics[scale = 0.60]{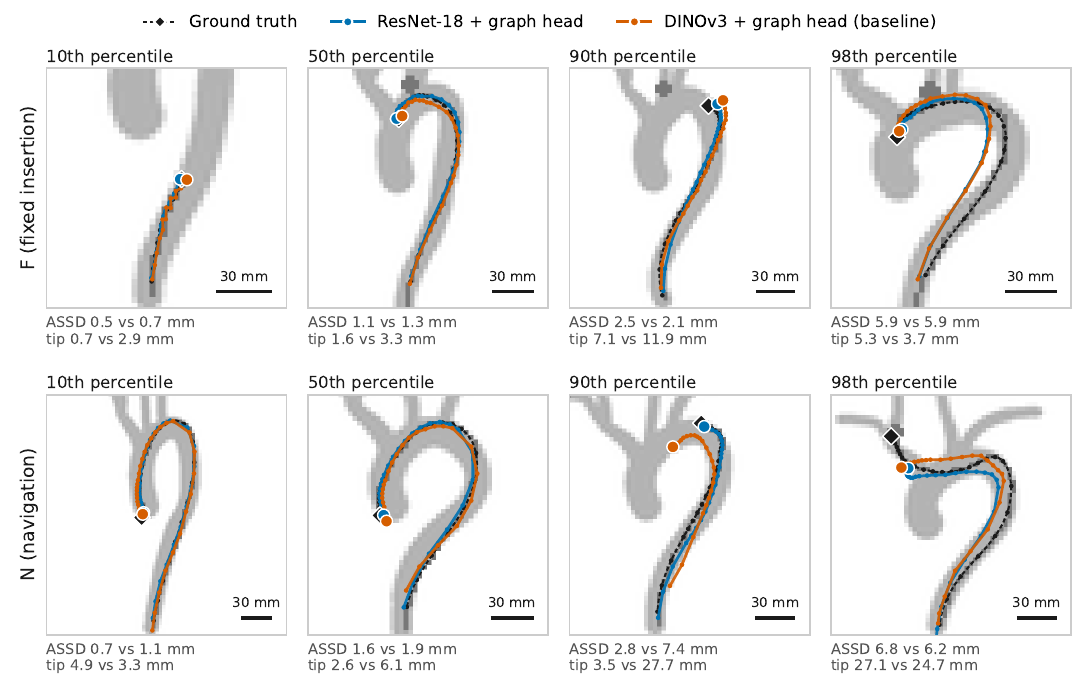}
\end{figure}

\subsection{Motion prediction models}
Coupling motion prediction models directly to the localisation resulted in poor motion prediction (Table~\ref{tab:results2}). On \textit{N}, a motion prediction model trained on ground truth history achieved a DirCos of 0.836 on the ground truth, but 0.390 when fed the DINOv3 localisation output. Using cross-fitted predictions, the DirCos improved to 0.615 and 0.750 when fed DINOv3 and ResNet predictions respectively ($p <0.001$ in both cases). With the ResNet-18 + graph head, the DirCos of 0.750 and EPE of 1.34\,mm/frame were also better than the constant and persistence benchmark in all 30 test episodes ($p <0.001$).

When the motion prediction model was trained and tested on ground truth with added noise, the resulting DirCos fell from 0.831 to 0.679 ($p <0.001$). When the model was given only the DINOv3 localisation model, it managed 0.602 ($p <0.001$). Using ResNet-18 + graph head predictions raised DirCos to 0.707 without retraining ($p <0.001$) and with retraining to 0.750 ($p <0.001$). On F, using the ResNet-18 instead of DINOv3 as localisation model provided no improvement in DirCos ($p=0.26$).

\begin{table}[]
\footnotesize
\caption{Train and test inputs for the motion prediction model. Constant floor: each node with velocity averaged over training set (same in every frame). Persistence floor: repeated the localiser's last observed one-frame displacement, shown for each localiser. DirCos: direction cosine, EPE: end-point error (mm/frame), \textit{N}: navigation dataset, \textit{F}: fixed-advance dataset.}
\begin{tabular*}{\textwidth}{@{\extracolsep\fill}lcccc}

\toprule
\textbf{Training input $\rightarrow$ test input} & \textbf{DirCos, \textit{N}} & \textbf{EPE, \textit{N}} & \textbf{DirCos, \textit{F}} & \textbf{EPE, \textit{F}} \\
\midrule
Floor: constant                                   & 0.200 & 2.480 & 0.637 & 2.667 \\
Floor: persistence (DINOv3 + graph head)          & 0.311 & 3.174 & 0.626 & 3.586 \\
Floor: persistence (ResNet-18 + graph head)       & 0.448 & 2.351 & 0.842 & 2.190 \\
\midrule
Ground truth $\rightarrow$ ground truth           & 0.836 & 1.070 & 0.983 & 0.560 \\
Ground truth $\rightarrow$ DINOv3 + graph head (naive) & 0.390 & 2.135 & 0.916 & 1.140 \\
Cross-fitted DINOv3 + graph head $\rightarrow$ same     & 0.615 & 1.623 & 0.953 & 0.864 \\
Cross-fitted ResNet-18 + graph head $\rightarrow$ same  & 0.750 & 1.344 & 0.973 & 0.700 \\
\bottomrule
\end{tabular*}
\label{tab:results2}
% \vspace{-20pt}
\end{table}

On \textit{N}, with the command history, the model outperformed the  kinematic rule with the same information (DirCos: 0.850 vs. 0.554, EPE: 1.03 vs. 1.89\,mm/frame  [$p < 0.001$]). When it also received the next command, DirCos increased to 0.922 against 0.824 for the kinematic rule using the same command and its EPE was lower (0.80 vs. 1.54\,mm/frame) (Table~\ref{tab:results3}). Both comparisons held in all 30 episodes ($p < 0.001$).

\begin{table}[]
\footnotesize
\caption{Navigation dataset (\textit{N}) as an input to the motion prediction model. All models are LSTMs retrained on cross-fitted predictions of the ResNet-18 + graph head. Last row is LSTM model retrained on cross-fitted predictions of the DINOv3 + graph head instead.}\label{tab4}

\begin{tabular*}{\textwidth}{@{\extracolsep\fill}lcc}
\toprule
\textbf{Input to the motion predictor (LSTM)} & \textbf{DirCos} & \textbf{EPE (mm/frame)} \\
\midrule
\textit{No-command floor: persistence}           & $+0.448$ & 2.351 \\
\textit{Command-history rule (past\_applied)}    & $+0.554$ & 1.885 \\
\textit{Next-command rule (next\_cmd)}           & $+0.824$ & 1.543 \\
\midrule
Localiser nodes only                             & $+0.750$ & 1.344 \\
+ command history                                & $+0.850$ & 1.025 \\
\textbf{+ command history + next command}        & $\mathbf{+0.922}$ & \textbf{0.798} \\
\midrule
Oracle: ground-truth 3D history, no command      & $+0.858$ & 0.982 \\
(DINOv3 + graph head localiser) + command history + next command   & $+0.903$ & 0.875 \\
\bottomrule
\end{tabular*}
\label{tab:results3}
\end{table}

\begin{figure}[b]

\caption{Predicted guidewire motion on held-out test frames using ResNet-18 + graph head localiser. Each arrow averages one segment of the wire (0--15, 15--30, 30--65, 65--100, 100--220, 220--340\,mm from the tip). Arrows show velocities over its nodes over frame $t$ to $t+3$.}

\centering
\includegraphics[scale = 0.6]{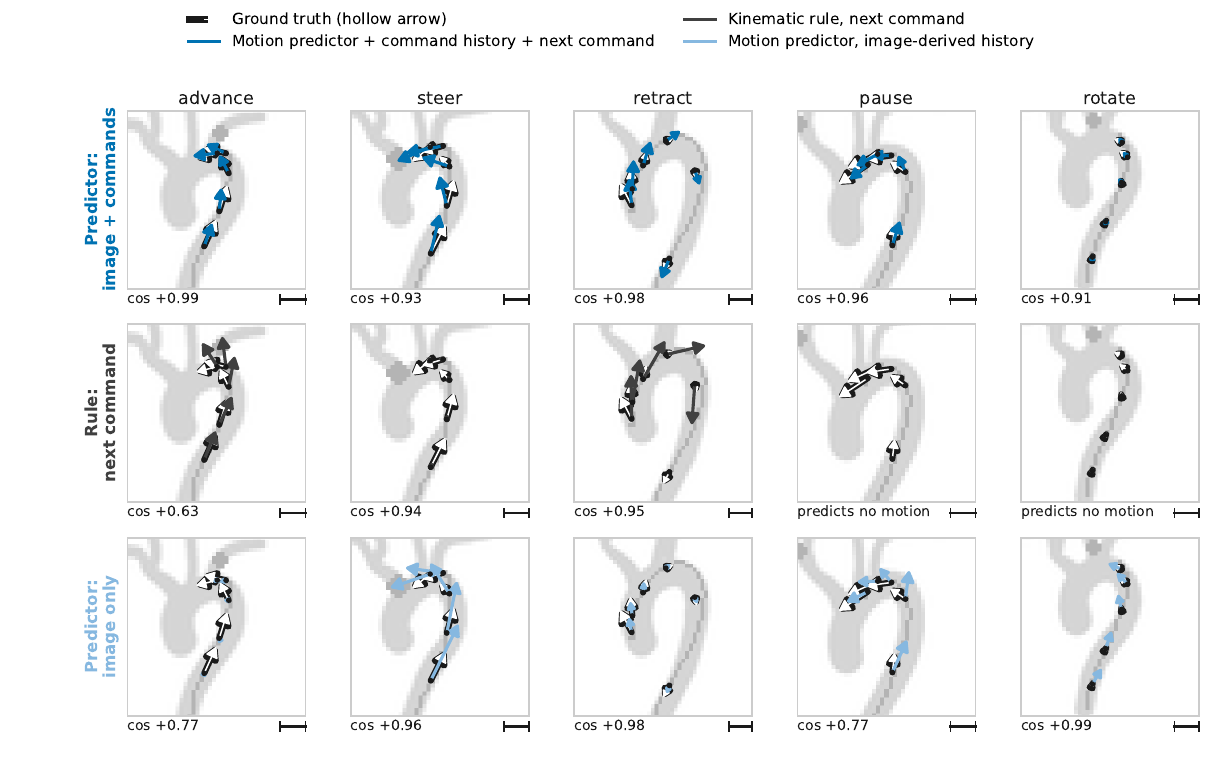}

\end{figure}

\subsection{Effects of node placements}

Using 33 tip anchored nodes fitted the same stretch of guidewire with increased accuracy (i.e., decreased ASSD) when compared to 10 tip anchored nodes (\textit{F}: 1.60\,mm vs. 1.94\,mm [$p\leq 0.001$]; \textit{N}: 1.87\,mm vs. 2.53\,mm [$p\leq 0.001$]). By section, 33 tip-anchored nodes had lower ASSD in the tip section ($p\leq 0.001$) whilst the 10 evenly spaced nodes had lower ASSD in the proximal base section ($p\leq 0.001$) and no difference was detected in the middle section (p $\geq 0.657$). However, for motion, evenly spaced nodes' displacements moved more along the wire as its length changed. It's displacement differed from the true motion by 58\% on \textit{N} and 59\% on \textit{F} (1.55 and 2.59\,mm/frame) compared to the tip anchored nodes of 16\% and 12\% (0.40 and 0.50\,mm/frame). Full results can be found in Supplementary S3.

\subsection{Guide3D dataset evaluation}
Without fine-tuning, no simulation trained localisation model improved upon the constant floor. Table~\ref{tab5} shows the results of models fine-tuned on Guide3D, with the fine-tuned ResNet-18 + graph head localiser having the lowest tip error at 24.1\,px when initialised with ImageNet. Starting with a clean simulation training added about 5\,px to the tip error with no difference noted in ASSD (+0.18\,px [$p = 0.542$]). Training the model on realistic corruption reduced the clean simulation tip error by 2.9\,px and lowered ASSD by 0.4\,px ($p = 0.007$) relative to the clean simulation training (illustrated in Supplementary S4). Its tip error was not significantly different from the ImageNet start ($p = 0.293$). Keeping the simulation backbone whilst starting the head with random weights led to no discernible difference against simulation trained ResNet + Graph head (+0.6\,px [$p = 1.0$]), whilst still worse than the ImageNet initialised ResNet + Graph head (+5.5\,px in 12/13 episodes, [$p = 0.0015$]). With the backbone frozen, simulation trained head reduced DINOv3 tip error (-3.0\,px [$p \leq 0.001$]) but not ResNet (+1.1\,px [$p = 1.0$]).

\begin{table}[]
\caption{Localisation on Guide3D after fine-tuning. Approximate mm in brackets (4.8 px/mm). Tip error: tip landmark. BE: Band error, mean landmark error within 0--30\,mm (tip), 30--100\,mm (mid) and 100--340\,mm (proximal) of the tip. 
$^\dagger$Mean of three seeds; other rows one seed. Best value per column in bold.}\label{tab5}
\footnotesize
\setlength{\tabcolsep}{3pt}
\begin{tabular*}{\textwidth}{@{\extracolsep\fill}lccccc}
\toprule

\textbf{Start before fine-tuning} & \textbf{Tip error} & \textbf{BE Tip} & \textbf{BE Mid} & \textbf{BE Proximal} & \textbf{ASSD} \\
\midrule
\multicolumn{6}{@{}l}{\textit{ResNet-18 + graph head}} \\
\quad ImageNet                                     & \textbf{24.1} (5.0) & \textbf{20.4} & \textbf{21.2} & \textbf{21.4} & 4.6 (1.0)          \\
\quad Simulation$^\dagger$                         & 29.4 (6.2)          & 24.5          & 25.5          & 24.9          & 4.9 (1.0)          \\
\quad Simulation backbone, random head             & 29.6 (6.2)          & 25.2          & 26.6          & 27.0          & 5.0 (1.0)          \\
\quad Simulation + realistic corruption$^\dagger$  & 26.5 (5.5)          & 21.9          & 22.4          & 22.8          & \textbf{4.5} (0.9) \\
\addlinespace
\multicolumn{6}{@{}l}{\textit{ResNet-18 (frozen) + graph head (control)}} \\
\quad Simulation head                              & 32.2 (6.7)          & 27.3          & 28.8          & 29.6          & 5.6 (1.2)          \\
\quad Simulation + realistic corruption            & 30.7 (6.4)          & 26.7          & 28.0          & 29.9          & 5.1 (1.1)          \\
\quad Random head                                  & 31.1 (6.5)          & 27.4          & 28.7          & 29.8          & 5.5 (1.2)          \\
\addlinespace
\multicolumn{6}{@{}l}{\textit{DINOv3 (frozen) + graph head (baseline)}} \\
\quad Simulation head$^\dagger$                    & 33.4 (7.0)          & 27.9          & 28.2          & 28.8          & 5.3 (1.1)          \\
\quad Simulation + realistic corruption$^\dagger$  & 33.8 (7.1)          & 27.4          & 28.0          & 29.1          & 5.3 (1.1)          \\
\quad Random head                                  & 36.0 (7.5)          & 29.1          & 28.7          & 29.4          & 6.0 (1.3)          \\
\addlinespace
% \multicolumn{6}{@{}l}{\textit{Floor}} \\
\textit{Floor} -- Constant wire                                & 131.0 (27.4)        & 131.1         & 128.8         & 112.3         & 58.1 (12.2)        \\
\bottomrule
\end{tabular*}
\end{table}

\section{Discussion}\label{sec12}
This study proposed a marker-free pipeline to estimate the guidewire state (position and motion) from fluoroscopy images. When both backbones were frozen and everything held equal, the ResNet-18 features were able to localise the guidewire more accurately than the DINOv3 features in simulation and on real phantom data (Guide3D), with the advantage more pronounced at the tip. For tip error, the advantage of the ResNet-18 backbone accounted for $\approx$30\% of the gap between the fine-tuned ResNet-18 + graph head and the frozen DINOv3 + graph head in simulation and $\approx$40\% on Guide3D when trained without a simulation start. As DINOv3 summarises the image into patches, it means that a wire of a few pixels wide will fill only a small section of said patch and therefore the exact location is represented more coarsely. This may be why ResNet-18 showed improvements over DINOv3.

Motion prediction trained on ground truth performed worse when given the localiser predictions. Training on these predictions recovered about half of the loss. With the command history, the motion predictor approached the model given ground-truth 3D history (DirCos: 0.850 vs. 0.858). and adding the next command improved the model further, beating the kinematic rule given the same command (DirCos: 0.922 vs. 0.824). The command therefore carries information that even perfect localisation does not. Without commands, localisation accuracy became the ceiling. A motion predictor trained on the ResNet-18 + graph head predictions achieved a DirCos of 0.750 against 0.615 of the motion prediction model trained on the DINOv3 + graph head predictions. This suggests that the advantage of better localisation carried through to motion prediction. With command, the accuracy of the localisation mattered less, only improving DirCos from 0.903 to 0.922.

Node density and anchoring served different needs. For localisation alone, evenly spaced nodes were at least as accurate as the anchoring and better at the proximal base, mostly due to the tip-anchored nodes leaving the wire based uncovered. However, evenly spaced nodes slide along the wire as the wire length changes, misstating the wire's true movement. Tip-anchored nodes are therefore favourable for a system that predicts motion, and adding a node at the proximal base of the wire could potentially improve accuracy in that section. On the Guide3D dataset, the ResNet-18 localisers outperformed the DINOv3 baseline. Even with both backbones frozen, the larger pre-trained vision backbone gave no advantage on real images. ResNet-18 + graph head pretrained on simulation image before fine-tuning performed worse than an ImageNet start. Pretraining on simulation with realistic corruptions help to recover about half of the cost.

This study has several limitations. The simulation only included Type-I aortic arches~\cite{Wu2026}. Additionally, A fine-tuned DINOv3 was not tested, hence the comparison only supports that the ResNet-18 features beat the frozen DINOv3. For guidewire representation, tip-anchored nodes leave the proximal base of the guidewire unrepresented (8--10\,mm on average). Furthermore, Guide3D provided neither commands nor the 3D guidewire geometry, so the motion predictor could not be evaluated on real phantom images and the effects of foreshortening are not known. Clinical data will likely share this limitation. However, our localiser relies on 2D images alone.

\section{Conclusion}\label{sec13}
This study aimed to estimate the position and the motion of the guidewire from fluoroscopy images, and to determine what the motion predictor requires from a localiser. Our proposed pipeline, ResNet-18 localiser with a graph head that used tip-anchored node placement scheme feeding a motion predictor trained on localiser's cross-fitted predictions, achieved both stages in simulation with its localiser outperforming a frozen DINOv3 on real fluoroscopy images. Ablations established what improves the predictor's performance; it must be trained on the localiser's output, its accuracy improves when supplied with a better localiser or policy commands and tip-anchoring provides better representation for motion predictor. Together, these results show that a motion predictor benefits most when coupled with an accurate localizer and given the policy's command. Future work should investigate the benefits of training localisation and motion prediction jointly and evaluate them on  real dataset with commands recorded.

\section*{Acknowledgements and Declarations}
Partial financial support was received from the WELLCOME TRUST (203148/A/16/Z), the EPSRC DTP (EP/R513064/1), and the MRC IAA 2021 KCL (MR/X502923/1). For Open Access, the Author has applied a CC BY public copyright license to any Author Accepted Manuscript version arising from this submission. The authors have no competing interests to declare.

%Bibliography
\bibliographystyle{unsrt}  
\bibliography{references}

\end{document}